\documentclass[letterpaper]{article} 
\usepackage{aaai2027}  
\usepackage[hyphens]{url}  
\usepackage{graphicx} 
\usepackage{natbib}  
\usepackage{caption} 
\usepackage{algorithm}
\usepackage{algorithmic}

\usepackage{newfloat}
\usepackage{listings}
\DeclareCaptionStyle{ruled}{labelfont=normalfont,labelsep=colon,strut=off} 
\floatstyle{ruled}
\newfloat{listing}{tb}{lst}{}
\floatname{listing}{Listing}

\usepackage{booktabs}

\usepackage{graphicx}
\usepackage{amsmath}
\usepackage{amsthm}
\usepackage{amsfonts}
\usepackage{amssymb}
\usepackage[table,xcdraw]{xcolor}

\newcommand{\argmax}{\mathop{\rm argmax}}
\usepackage{tabularx}
\newtheorem{proposition}{Proposition}

\title{Learning Stable Visual Tokens for Predictive Robot Control}
\author{
    Heeseok Jung\textsuperscript{\rm 1},
    Soo-Kyoung Sohn\textsuperscript{\rm 3},
    Minjae Won\textsuperscript{\rm 2},
    Kun Hoon Kim\textsuperscript{\rm 2},
    Eun-Sol Kim\textsuperscript{\rm 1, \rm 2, \rm 3}\corresponding
}
\affiliations{
    \textsuperscript{\rm 1}Dept. of Computer Science, Hanyang University\\
    \textsuperscript{\rm 2}Dept. of Artificial Intelligence, Hanyang University\\
    \textsuperscript{\rm 3}Dept. of Artificial Intelligence Application, Hanyang University\\

    Seoul 04763, Republic of Korea\\
    \{heeseokjung, sksohn01, zaezae01, uoouoa6, eunsolkim\}@hanyang.ac.kr
}

\begin{document}

\maketitle

\begin{abstract}
Reliable robot control requires anticipating how a visual scene will evolve following an action. Prior work models this through video prediction in a compact visual token space. However, despite remarkable progress in video prediction, semantically consistent future prediction remains a major challenge. We argue that an important factor underlying this limitation is the instability of visual tokenization. Since existing visual tokenizers are primarily optimized for frame reconstruction, they often produce spurious changes in token assignments across time, introducing unnecessary uncertainty into temporal prediction and leading to inconsistent visual plans. To investigate this phenomenon, we analyze the geometry of the tokenizer's latent space and show that insufficient separation between latent modes is associated with unstable token assignments and degraded prediction quality. Motivated by this observation, we propose a contrastive tokenizer training objective that explicitly encourages mode separation while preserving reconstruction fidelity. We integrate the resulting tokenizer, which yields temporally stable visual tokens, into a standard autoregressive video prediction framework and evaluate it on three complementary benchmarks spanning language-conditioned video prediction, visual planning, and robot manipulation. Our method achieves state-of-the-art performance across all benchmarks and, importantly, improves downstream model-predictive control performance on robotic manipulation tasks.
\end{abstract}

\begin{links}
    \link{Code}{https://github.com/heeseokjung/disco-vid}
\end{links}

\section{Introduction}
Reliable robot control requires anticipating how the environment will evolve before an action is executed \cite{finn2017deep}. Rather than reacting only to the current observation, modern robot systems increasingly rely on predictive world models that imagine future visual observations and use them for planning \cite{du2023learning, bu2024closed, wu2024ivideogpt}. By predicting future scene evolution directly in the visual domain, these models provide a common interface for decision-making across different robotic platforms and manipulation tasks.

\begin{figure}
  \centering
   \includegraphics[width=\linewidth]{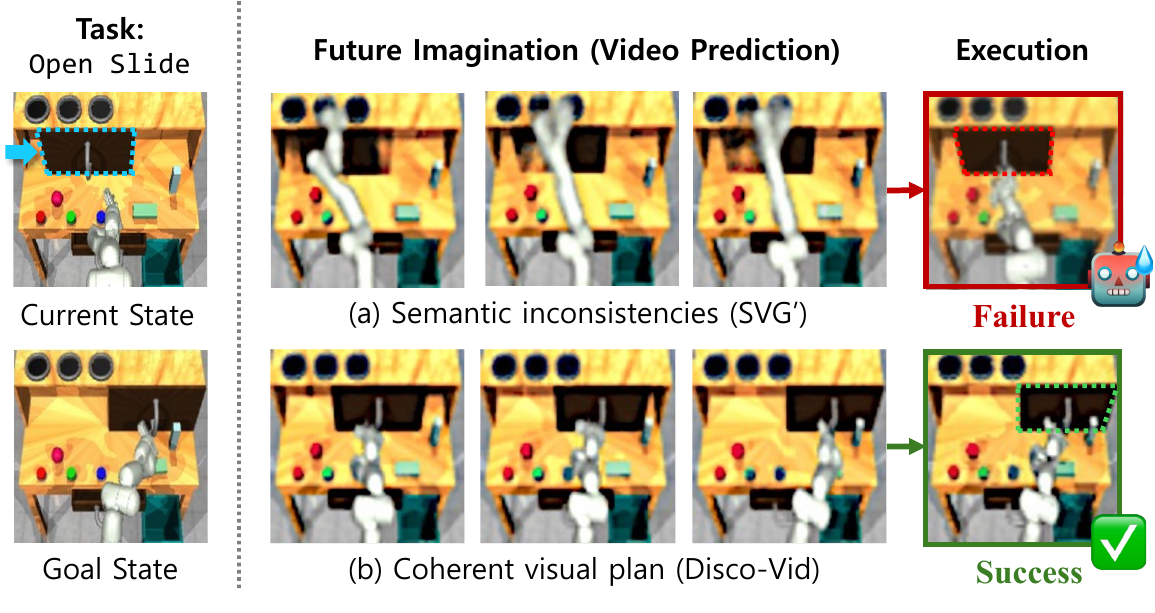}
  \caption{
  A representative example showing the importance of semantic consistency in video prediction-based robot control \cite{tian2023control}.
  (a) Semantic inconsistencies in the synthesized visual plan distort the task-relevant region (\texttt{slide}) and lead to downstream control failure.
  (b) The proposed method predicts a semantically coherent scene evolution, providing a reliable visual plan that results in successful execution.}
  \label{fig:fig1}
\end{figure}

To this end, researchers have studied video prediction, where a model forecasts possible future frames from past observations under actions or task instructions.
Recent advances in video prediction have significantly improved the realism of synthesized future observations through autoregressive \cite{hu2022make, villar2025object}, diffusion \cite{gu2023seer, wang2025tiv}, and neural ODE-based \cite{xu2024tiv} models. However, visually realistic predictions do not necessarily provide reliable representations for downstream robot planning \cite{tian2023control}. In practice, generated videos often exhibit semantic inconsistencies such as object identity switches, appearance flickering, or incorrect object interactions. These errors accumulate over time and may ultimately lead to planning or control failures (Figure~\ref{fig:fig1}).

Most existing studies attribute these failures to limitations of the temporal prediction model and therefore focus on designing increasingly sophisticated predictors. We instead revisit an often overlooked component of robot world models—the visual tokenizer.
Although visual tokenizers provide the latent representation on which temporal prediction operates, they are typically optimized only for reconstructing individual frames. As a result, semantically similar observations may receive different token assignments across adjacent frames, introducing unnecessary uncertainty into temporal prediction.

We investigate this phenomenon from the perspective of latent-space geometry and show that unstable token assignments originate from insufficient separation between competing latent modes.
Using a Gaussian mixture model (GMM) perspective, we measure the degree of overlap between latent modes and show that poor separation correlates with unstable token assignments and degraded video prediction performance.
Motivated by this observation, we propose a novel tokenizer training method that promotes stable and discriminative latent tokens.
Specifically, our approach introduces a surrogate objective that sharpens the posterior assignment of tokens while preventing codebook collapse.

We implement the proposed objective in a standard autoencoder-based discrete tokenizer using a vision transformer (ViT) \cite{dosovitskiy2020image} for both encoder and decoder.
Combined with an autoregressive video prediction framework, the resulting system, which we call \texttt{Disco-Vid}, produces temporally stable token sequences and significantly improves semantic coherence in the predicted frames.

We evaluate $\texttt{Disco-Vid}$ on three complementary benchmarks spanning language-conditioned video prediction \cite{hu2022make}, visual planning \cite{ebert2021bridge}, and robot manipulation \cite{tian2023control}.
Our method achieves new state-of-the-art results on all benchmarks and demonstrates that improved semantic coherence translates into meaningful gains in control success rates.
This control-oriented evaluation goes beyond prior studies for video prediction, which are primarily focused on the visual fidelity of synthesized frames.

\noindent Our main contributions are summarized as follows:
\begin{itemize}
\item We analyze the latent space geometry of visual tokenizers and show that poor separation between latent modes leads to unstable token assignments and degraded temporal consistency.
\item We propose a tokenizer training method that promotes stable and discriminative latent tokens through a contrastive surrogate objective.
\item We integrate the proposed tokenizer into an autoregressive video prediction framework and achieve state-of-the-art results on three video prediction benchmarks.
\end{itemize}
\noindent\textbf{Method Overview.}
The proposed method is presented in two parts.
We first characterize temporal token instability as a bottleneck for consistent temporal prediction.
Through an analysis of the latent-space geometry, we associate this instability with insufficient separation between latent modes.
This finding motivates our contrastive tokenizer training objective that promotes mode separation, yielding stable and discriminative tokens.
The second part presents \texttt{Disco-Vid}, which incorporates the proposed tokenizer into an autoregressive framework for video prediction.

\section{Temporally Stable Visual Tokenization}\label{sec:3} 
Visual tokenizers compress high-dimensional observations into compact latent representations on which video prediction models operate. 
Since they are typically optimized for frame-level reconstruction, however, their temporal assignment consistency remains unconstrained.
Consequently, small variations between adjacent frames can induce disproportionate changes in token assignments. 
These changes introduce artificial variation into the latent sequence and may manifest as identity drift, attribute changes, or appearance flickering in predicted videos. 
We refer to this phenomenon as \textit{temporal token assignment instability} and examine its relationship with consistent temporal prediction.

\subsection{Temporal Token Assignment Stability}
We introduce two proxy metrics for local temporal token stability.
Given temporally adjacent frames $I_t$ and $I_{t+1}$, and the corresponding discrete token indices $q_t$ and $q_{t+1}$ produced by a tokenizer, we define
\begin{align}
\Gamma_A&=\mathbb{E}_{t,i,j}[\mathbf{1}\{q_t^{(i,j)}=q_{t+1}^{(i,j)}\}],\label{eq:agreement}\\
\Gamma_{S}&=\mathbb{E}_t[D_\text{JS}(\pi(q_t)\,||\,\pi(q_{t+1}))],\label{eq:dist_shift}
\end{align}
where $\pi(\cdot)$ denotes the empirical distribution over token indices.
$\Gamma_A$ measures position-wise token index agreement and $\Gamma_S$ measures distributional drift (Jensen-Shannon divergence) in token usage.
Higher $\Gamma_A$ and lower $\Gamma_S$ indicate more stable tokenization.

Since natural scene evolution (e.g., object movement) may also change tokens at fixed spatial positions, we interpret these quantities as local proxies under the assumption that adjacent observations differ only marginally over a single time step.
They capture complementary aspects of temporal stability and are used solely for latent-space analysis, not as training objectives.
As shown in Table~\ref{tab:latent_analysis}, more stable token assignments are generally associated with higher-quality future predictions, highlighting temporal stability as an important property of the latent representation.

\begin{table*}[htb!]
\centering
\small
\caption{Analysis showing the relationship between latent space geometry ($\hat{H}[r(\mathbf{x})]$), temporal token-assignment stability ($\Gamma_A, \Gamma_S$), and video prediction performance across different tokenizer training methods. All methods share the same model architecture and differ only in their training strategies.}
\vspace{-0.2cm}
\begin{tabular}{lccccccccc}
\toprule
Method\hspace{1cm} & $\hat{H}[r(\mathbf{x})]\downarrow$ & $\Gamma_A\uparrow$ & $\Gamma_S\downarrow$ & rPSNR$\uparrow$ & rSSIM$\uparrow$ & rLPIPS$\downarrow$ & gPSNR$\uparrow$ & gSSIM$\uparrow$ & gLPIPS$\downarrow$ \\ \hline\addlinespace
VQ-VAE \shortcite{van2017neural} & 0.0888 & 0.4105 & 0.0808 & 43.29 & 0.9895 & \textbf{0.0144} & 33.95 & 0.9622 & 0.0472 \\ 
VA-VAE \shortcite{yao2025reconstruction} & 0.0862 & 0.4176 & 0.0860 & \textbf{43.38} & \textbf{0.9898} & 0.0150 & 34.04 & 0.9624 & 0.0468 \\
RAE \shortcite{zheng2025diffusion} & 0.0750 & 0.5691 & 0.0493 & 41.19 & 0.9860 & 0.0193 & 33.81 & 0.9597 & 0.0482 \\
Ours & \textbf{0.0371} & \textbf{0.6955} & \textbf{0.0221} & 43.28 & 0.9895 & 0.0177 & \textbf{34.41} & \textbf{0.9638} & \textbf{0.0454} \\
\bottomrule
\end{tabular}\label{tab:latent_analysis}
\end{table*}

\subsection{Insights from Latent Space Analysis}

We next investigate the source of temporal assignment instability. 
We hypothesize that instability arises when competing modes in the tokenizer's latent distribution are insufficiently separated. 
In an overlapping region, a representation may be similarly compatible with multiple assignments. 
Small perturbations in appearance or encoder features can then inconsistently change the assigned token, even when the semantic content remains consistent.

To investigate this hypothesis, we analyze the latent space geometry using a Gaussian mixture model (GMM).
Specifically, we model latent distribution $p(\mathbf{x})$ as a mixture of Gaussians,
\begin{align}
p(\mathbf{x})=\sum_{k=1}^K \pi_k\mathcal{N}(\mathbf{x};\mu_k,\Sigma_k),
\end{align}
and we fit this model with latent representations of the tokenizer.
Under this model, the posterior probability that a latent representation $\mathbf{x}$ belongs to the $k$-th component is
\begin{align}
r_k(\mathbf{x})=\frac{\pi_k\mathcal{N}_k(\mathbf{x})}{\sum_{j=1}^{K}\pi_j\mathcal{N}_j(\mathbf{x})}.
\end{align}
When distinct modes are well separated, this posterior becomes sharply concentrated around a single component.
Conversely, strong overlap between modes results in diffuse posteriors.
We therefore quantify the degree of overlap using the entropy of the posterior assignment
\begin{align}
H[r(\mathbf{x})]=-\frac{1}{\log K}\sum_{k=1}^K r_k(\mathbf{x}) \log r_k(\mathbf{x}),
\end{align}
which lies in $[0,1]$ due to normalization with $\log K$.
We estimate the average assignment ambiguity over $N$ latent representations as
\begin{align}
\hat{H}[r(\mathbf{x})]\triangleq \mathbb{E}_{\mathbf{x}\sim p(\mathbf{x})}[H[r(\mathbf{x})]]
\approx\frac{1}{N}\sum_{i=1}^N H[r(\mathbf{x}^{(i)})].\label{eq:posterior_entropy}
\end{align}

As shown in Table~\ref{tab:latent_analysis}, we empirically find that tokenizers with reduced mode overlap (lower posterior entropy) exhibit more stable token assignments across adjacent frames (higher $\Gamma_A$ and lower $\Gamma_S$), and they also tend to show improved video prediction performance.
This supports our hypothesis that latent mode separation contributes to temporally stable tokenization.
The supplementary material provides theoretical support for our hypothesis and implementation details of the latent space analysis.

\subsection{Stable Tokenization with Mode Separation}
\begin{figure*}[htb!]
    \centering
    \includegraphics[width=\linewidth]{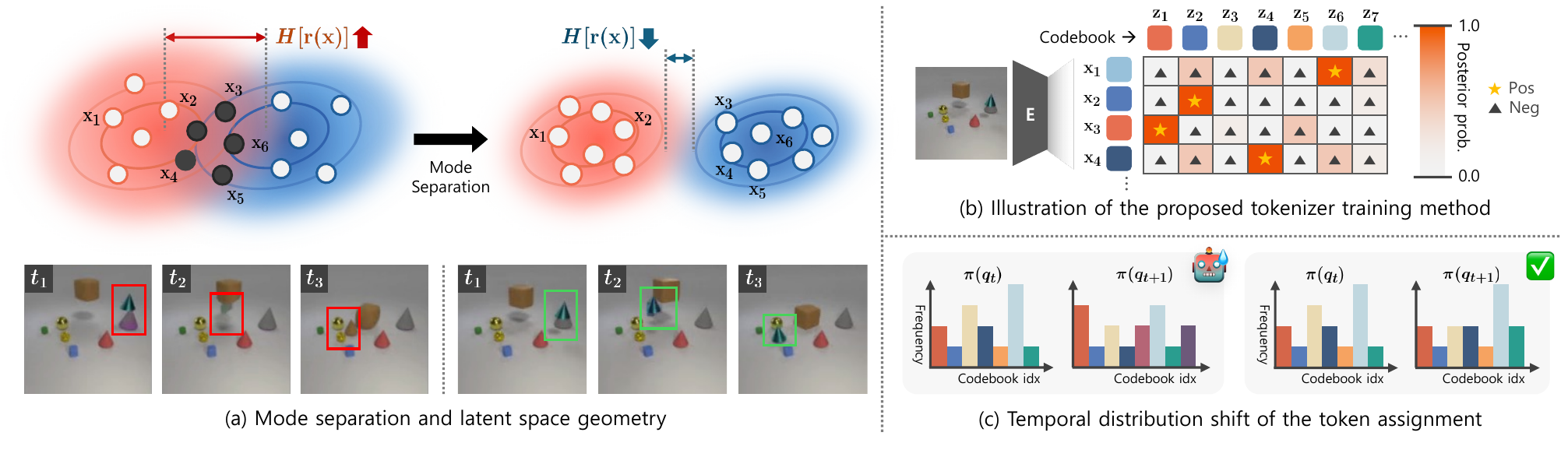}
    \caption{Overview of the proposed method.
(a) Mode separation and latent-space geometry. Poor separation between latent modes induces ambiguity in overlapping regions, leading to temporally unstable token assignments. 
(b) Illustration of the proposed tokenizer training. 
To encourage a clear separation between modes, we introduce a contrastive loss along with a codebook-diversity regularizer. 
(c) Temporal distribution shift of token assignments. A smaller frame-to-frame distribution shift indicates more temporally stable tokenization, which is crucial for coherent video prediction.
    }
    \label{fig:architecture}
\end{figure*}

Motivated by this finding, we propose a tokenizer training strategy that encourages stronger separation among latent modes (Figure~\ref{fig:architecture}).
A straightforward approach would be to minimize the entropy in Eq.~(\ref{eq:posterior_entropy}); however, this objective is difficult to optimize in practice.
Entropy estimation with finite samples is unstable, and naive minimization may lead to degenerate solutions where all samples collapse into a single latent mode.

Instead, we introduce a surrogate objective based on the InfoNCE contrastive loss~\cite{oord2018representation}, which provides a stable proxy for sharpening posterior assignments.
Let $\mathbf{Q}\in\{1,\cdots,K\}$ denote the discrete code index, and we instantiate $\tilde{r}_k(\mathbf{x})=p(\mathbf{Q}=k|\mathbf{x})$ as a soft posterior induced by the distance between representation $\mathbf{x}$ and codebook vectors $\{\mathbf{z}_k\}_{k=1}^K$.
Since vector quantization can be interpreted as a parametric K-means clustering \cite{huh2023straightening}, we view each codebook vector as a representative of local modes in the latent distribution.
Based on this interpretation, we construct the following objective:
\begin{align}\label{eq:nce}
\mathcal{L}_{\text{NCE}}
=
\mathbb{E}_{\mathbf{x}}
\left[
-\log
\frac{\exp(-d(\mathbf{x},\mathbf{z}_{q(\mathbf{x})})/\tau)}
{\sum_{k=1}^K \exp(-d(\mathbf{x},\mathbf{z}_k)/\tau)}
\right],
\end{align}
where $d(\cdot,\cdot)$ denotes Euclidean distance.
Minimizing this loss increases the margin between the assigned code and competing alternatives, thereby sharpening the posterior distribution and indirectly reducing entropy.

However, optimizing $\mathcal{L}_{\text{NCE}}$ alone may still lead to degenerate solutions in which all samples map to a single code.
To avoid this collapse, we regularize the codebook by encouraging diversity among code vectors:
\begin{align}
\mathcal{L}_{\text{reg}}
=
\cfrac{1}{K^2}\|\mathbf{Z}\mathbf{Z}^{\top}-\mathbf{I}\|_F^2,
\end{align}
where $\mathbf{Z}\in\mathbb{R}^{K\times D}$ contains $L_2$-normalized codebook vectors.
This regularizer discourages redundant codes and empirically improves codebook utilization.

We implement the proposed objective in a discrete autoencoder with ViT-based \cite{dosovitskiy2020image} encoder-decoder architectures and a vector-quantization bottleneck \cite{yu2021vector}.
Training follows a standard VQ-VAE \cite{van2017neural} recipe with reconstruction, vector-quantization, and perceptual (LPIPS) losses \cite{zhang2018unreasonable}, augmented with the proposed objectives:
\begin{align}
\mathcal{L}
=
\mathcal{L}_{\text{recon}}
+
\mathcal{L}_{\text{VQ}}
+
\mathcal{L}_{\text{perceptual}}
+
\gamma_1\mathcal{L}_{\text{NCE}}
+
\gamma_2\mathcal{L}_{\text{reg}},
\end{align}
where $\gamma_1$ and $\gamma_2$ are loss weighting hyperparameters.

As shown in Table~\ref{tab:latent_analysis}, the proposed objective significantly reduces the degree of mode overlap in the latent distribution, as reflected by lower posterior entropy, which leads to improved temporal stability of token assignments across adjacent frames.
As a result, it achieves the best video prediction performance among the compared methods while maintaining competitive reconstruction quality.

Moreover, we compare it against two different recent tokenizer training approaches \cite{yao2025reconstruction, zheng2025diffusion} leveraging discriminative semantic features of DINOv2 \cite{oquab2023dinov2}, and we outperform both methods in terms of generation quality.
The representation alignment of VA-VAE \cite{yao2025reconstruction} yields only marginal improvements despite leveraging pre-trained visual representations \cite{oquab2023dinov2}. 
Even though RAE \cite{zheng2025diffusion} shows improved semantic separation and temporal stability of token assignment by using a frozen DINOv2 encoder, it significantly compromises reconstruction power, which results in suboptimal generation performance.
\section{Autoregressive Video Prediction Framework}
\label{sec:ar}
In this section, we introduce an autoregressive video prediction framework with the proposed tokenizer.
To fully leverage the proposed tokenizer, we design an autoregressive video prediction framework that operates directly in the stabilized token space.
Because the predictor models temporal dynamics over discrete tokens, the structure and stability of the tokenizer critically influence the coherence of generated videos.
Our framework, \texttt{Disco-Vid}, is therefore built to explicitly exploit the improved token stability provided by the proposed tokenizer.
\begin{table*}[htb!]
\centering

\begin{minipage}[c]{0.64\textwidth}
\centering
\small
\caption{Quantitative results on CATER-GEN-v2 dataset \cite{hu2022make}. $\dagger$ denotes our reproduced version.}
\vspace{-0.2cm}
\resizebox{\linewidth}{!}{
\begin{tabular}{lcccccc}
\toprule
Method & gPSNR$\uparrow$ & gSSIM$\uparrow$ & gLPIPS$\downarrow$ & STREAM-T$\uparrow$ & STREAM-F$\uparrow$ & STREAM-D$\uparrow$ \\ \hline
\multicolumn{7}{l}{\cellcolor[HTML]{EFEFEF}$64\times64$ resolution} \\ \hline
TextOCVP & 32.98 & 0.92 & 0.03 & 0.9194 & 0.1270 & 0.0162 \\
Disco-Vid (Ours) & \textbf{35.95} & \textbf{0.96} & \textbf{0.02} & \textbf{0.9989} & \textbf{0.9976} & \textbf{0.9958} \\ \hline
\multicolumn{7}{l}{\cellcolor[HTML]{EFEFEF}$128\times128$ resolution}  \\ \hline
MAGE  & 32.54 & 0.95 & 0.22 & 0.9580 & 0.4777 & 0.2570 \\
MAGE+ & 32.58 & 0.95 & 0.11 & 0.9941 & 0.9567 & 0.9863 \\
TiV-ODE$^\dagger$  & 30.82 & 0.89 & 0.28 & 0.8910 & 0.3830 & 0.1712 \\
Seer  & 18.51 & 0.86 & 0.42 & - & - & - \\
TIV-Diffusion  & 32.66 & 0.95 & 0.09 & - & - & - \\
Disco-Vid (Ours) & \textbf{34.41} & \textbf{0.96} & \textbf{0.04} & \textbf{0.9971} & \textbf{0.9981} & \textbf{0.9976} \\ \bottomrule
\end{tabular}\label{tab:cater_gen_v2}
}

\end{minipage}
\hfill
\begin{minipage}[c]{0.33\textwidth}

\centering
\small
\caption{Quantitative results on Bridge dataset \cite{ebert2021bridge}.}
\setlength{\tabcolsep}{2.5pt}
\resizebox{\linewidth}{!}{
\begin{tabular}{lccc}
\toprule
Method\hspace{2cm} & gPSNR$\uparrow$ & gSSIM$\uparrow$ & gLPIPS$\downarrow$ \\ \hline\addlinespace
MAGE & 16.77 & 0.65 & 0.51 \\
Seer & 12.73 & 0.55 & 0.45 \\
TIV-Diffusion & 17.85 & 0.76 & 0.24 \\
Disco-Vid (Ours) & \textbf{18.30} & \textbf{0.77} & \textbf{0.23} \\
\bottomrule
\end{tabular}\label{tab:bridge}
}
\end{minipage}

\end{table*}
\begin{figure*}
    \centering
    \includegraphics[width=\linewidth]{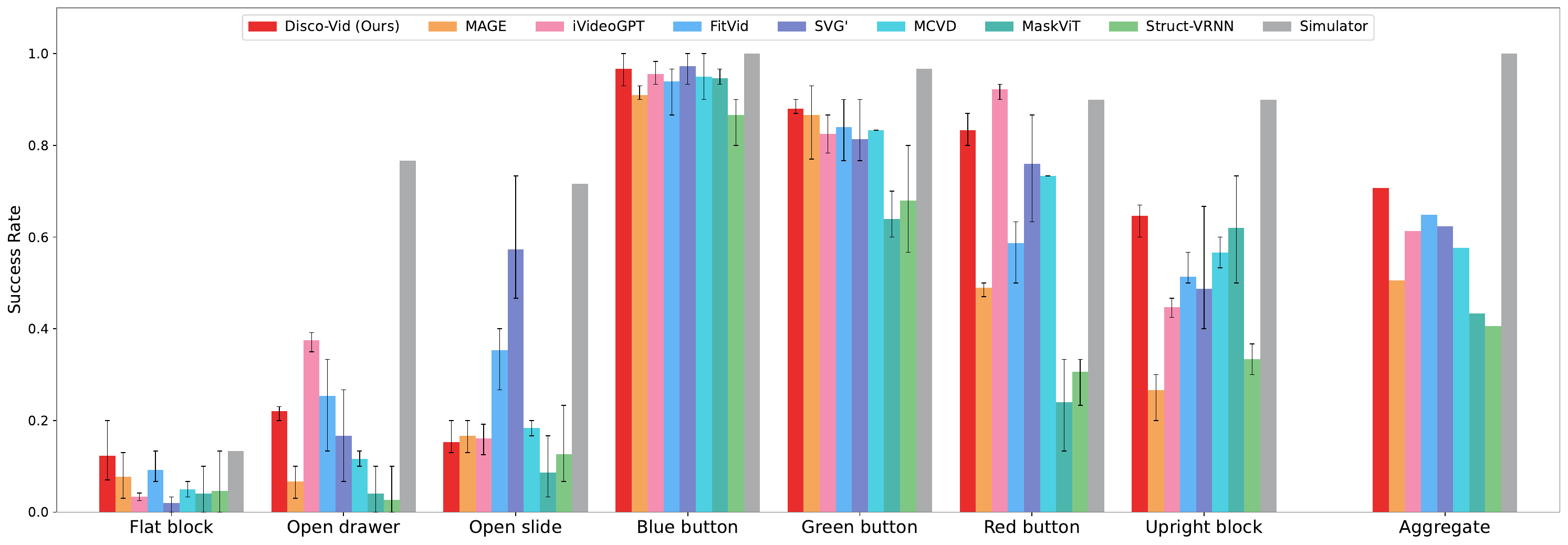}
    \caption{Task success rate comparison on the RoboDesk \cite{kannan2021robodesk} environment of VP$^2$ \cite{tian2023control} benchmark. We report the success rate for each of seven tabletop manipulation tasks as well as the aggregate score in the rightmost column, which is computed by averaging the success rate relative to the ground-truth simulator over the seven tasks. The success rate is averaged across three runs for each task, initialized with different random seeds. The black vertical bars show the min–max range.
    }
    \label{fig:vp2_results}
    \vspace{-0.3cm}
\end{figure*}

\subsection{Problem Setup: Video Prediction}\label{sec:4.1}
Given the observed frame history $I_{0:t}$ and an auxiliary input $y$ specifying the intended evolution of the scene, video prediction aims to generate the corresponding future frame sequence $I_{t+1:T-1}$.
The task specification $y$ may take the form of continuous actions or natural language instructions describing the desired future state, and the generated sequence should remain consistent with the visual context $I_{0:t}$.
Formally, the model learns the conditional distribution
\begin{align}
p(I_{t+1:T-1}|I_{0:t},y).
\end{align}
The model is trained on paired samples $(I_{0:T-1}, y)$ drawn from a dataset $\mathcal{D}$ by maximizing the likelihood
\begin{align}
\theta^*=\argmax_{\theta}\,
\mathbb{E}_{(I_{0:T-1},y)\sim\mathcal{D}}
\left[\log p_{\theta}(I_{t+1:T-1}|I_{0:t},y)\right].
\end{align}
Future predictions are obtained by sampling from the learned conditional distribution,
\begin{align}
\hat{I}_{t+1:T-1}\sim p_{\theta^*}(I_{t+1:T-1}|I_{0:t},y),
\end{align}
which are then compared with the ground-truth sequence for evaluation.

\subsection{Autoregressive Video Prediction}\label{sec:4.2}
Following standard practice, we adopt a two-stage training procedure in which a discrete tokenizer is trained on individual frames, followed by an autoregressive predictor $p_{\theta}(\cdot)$ that models temporal dynamics in the resulting latent space.

Once the tokenizer has been trained, it independently encodes each frame into discrete latent tokens:
\begin{align}
    \mathbf{q}_s=\mathcal{F}(I_s),\qquad s=0,\cdots,T-1.
\end{align}
A separate encoder maps the condition $y$ to a condition embedding $\tilde{\mathbf{y}}$.
The condition embedding is then fused with the latent tokens of the observation history $\mathbf{q}_{0:t}$ through cross-attention, yielding a context representation
\begin{align}
    \mathbf{h}=\texttt{cross-attn}(\mathbf{q}_{0:t}, \tilde{\mathbf{y}}).
\end{align}
This representation captures both the observed visual context $I_{0:t}$ and the intended evolution of the scene specified by $y$.
We use an autoregressive Transformer decoder to model the future latent sequence $\mathbf{q}_{t+1:T-1}$.
Its conditional distribution factorizes over future frames as
\begin{align}
    p_{\theta}(\mathbf{q}_{t+1:T-1}|\mathbf{q}_{0:t},y)=\prod_{\tau=t+1}^{T-1} p_{\theta}(\mathbf{q}_\tau|\mathbf{q}_{< \tau},\mathbf{h}).
\end{align}

To alleviate exposure bias \cite{ren2025beyond}, the model predicts all latent tokens associated with the next frame at each step, rather than predicting one token at a time.
The future latent sequence is sampled according to $\hat{\mathbf{q}}_{t+1:T-1}\sim p_{\theta}(\mathbf{q}_{t+1:T-1}|\mathbf{h})$ and finally mapped back to pixel space with the decoder,
\begin{align}
    \hat{I}_{t+1:T-1}=\mathcal{G}(\hat{\mathbf{q}}_{t+1:T-1}).
\end{align}
Since each predicted latent frame can be decoded independently, the decoding can be parallelized across frames for efficiency.

\section{Experiments}\label{sec:experiment}
\subsection{Benchmarks and Evaluation Setup}
\noindent\textbf{Benchmarks.}
We evaluate our method on three complementary benchmarks that share a common video prediction formulation, in which the model predicts possible future frames from observed frames and a task specification.
CATER-GEN-v2 \cite{hu2022make} offers a controlled setting for evaluating semantic consistency in language-conditioned video prediction.
VP$^2$ \cite{tian2023control} evaluates whether improvements in video prediction translate into better downstream control performance.
Bridge \cite{ebert2021bridge} extends our evaluation beyond synthetic environments to real-world robotic manipulation videos.
This benchmark suite allows us to examine whether temporally stable tokenization consistently benefits video prediction across different types of task specifications and visual domains.
Further details on each setting are provided in the supplementary material.

\noindent\textbf{Evaluation.}
We evaluate the frame-wise prediction accuracy with PSNR \cite{huynh2008scope}, SSIM \cite{wang2004image}, and LPIPS \cite{zhang2018unreasonable} by default to make a fair comparison with previous works.
However, these image-level metrics are not well-suited to evaluate object-level semantic consistency across consecutive frames.
Therefore, we use the recently proposed STREAM \cite{kim2024stream} for a thorough evaluation, where both spatial and temporal aspects of videos are considered by frequency-based matching in feature space.
In the case of VP$^2$, we follow the official evaluation protocol and report the success rate for each of the seven tasks, as well as an aggregate score computed by averaging the performance relative to the ground-truth simulator.
We report success rates averaged across three runs for each task, initialized with different random seeds.
Additional implementation details on the architecture and training setup are provided in the supplementary material.

\begin{figure*}[htb!]
    \centering
    \includegraphics[width=\linewidth]{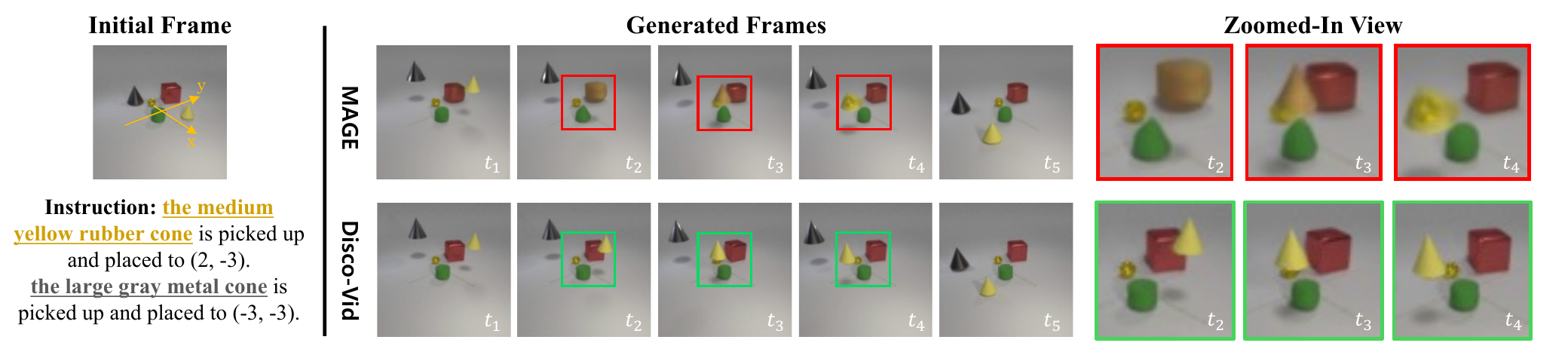}
    \caption{Qualitative comparison of generated frames between MAGE \cite{hu2022make} and the proposed method. The frames generated by MAGE exhibit visual inconsistencies, where the semantic identity of the object fluctuates over time. In contrast, our method makes semantically coherent predictions with stable token assignment due to the inter-semantic separation in the latent space.}
    \label{fig:cater_qualitative}
    \vspace{-0.5cm}
\end{figure*}

\subsection{Quantitative Results on CATER-GEN-v2 }
We compare the proposed method with baselines that span both continuous \cite{gu2023seer, wang2025tiv, villar2025object} and discrete \cite{hu2022make, hu2023benchmark, xu2024tiv} tokenizer designs and employ diverse predictor architectures, including autoregressive Transformers \cite{hu2022make, hu2023benchmark, villar2025object}, neural ODEs \cite{xu2024tiv}, and diffusion models \cite{gu2023seer, wang2025tiv}.
TiV-ODE \cite{xu2024tiv} was reproduced by us, as the official implementation is not provided.
For a fair comparison with previous works, we primarily evaluate our method at a resolution of $128\times 128$. 
However, because TextOCVP \cite{villar2025object} reports only $64\times64$ results, we exceptionally trained our model at $64\times 64$ to compare against it.
The remaining settings for training and evaluation strictly follow the original settings in \cite{hu2022make}.

As shown in Table \ref{tab:cater_gen_v2}, the proposed method outperforms all baselines across image- and video-level metrics by a meaningful margin.
It is worth noting that even with powerful predictors such as diffusion models, a semantically entangled latent space may adversely affect the performance of the generative model.
We also observe that downscaling images to a lower resolution reduces high-frequency details, which in turn induces a more semantically organized latent space and improves generation performance.
Nevertheless, our method trained on $128\times128$ is still comparable to TextOCVP trained on $64\times64$, showing that our approach learns a robust, semantically structured latent space even under higher-resolution, high-frequency inputs.

\subsection{Quantitative Results on VP$^2$}
We further evaluate the proposed method on model predictive control (MPC) with video prediction by replacing the text condition with action parameters.
Specifically, context frames $I_{0:t}$ and an action sequence $a_{0:t+\tau-1}$ are given as conditions, and the goal is to predict expected observations $I_{t+1:t+\tau}$.
Implementation details of adjusting our method for MPC are provided in the supplementary material.
We compare our method with seven baselines: (i) large-scale pre-trained world models \cite{wu2024ivideogpt}, (ii) end-to-end video prediction models \cite{babaeizadeh2021fitvid, villegas2019high}, (iii) keypoint-based models \cite{minderer2019unsupervised}, (iv) diffusion models \cite{voleti2022mcvd}, (v) autoregressive masked generation models \cite{gupta2022maskvit}, and (vi) autoregressive models with a standard VQ tokenizer \cite{hu2022make}.
The ground-truth simulator is included as a performance upper bound.
Since all methods use the same control policy \cite{williams2016aggressive} prescribed by the benchmark setting, we can evaluate the video prediction models in isolation.

The success rates for the seven tabletop manipulation tasks are presented in Figure \ref{fig:vp2_results}.
The proposed method achieves state-of-the-art performance in terms of the aggregate score.
Notably, MAGE \cite{hu2022make} shares our autoregressive prediction architecture but employs a standard VQ-VAE tokenizer. Replacing it with the proposed tokenizer improves the aggregate score from 0.50 to 0.71, indicating that the control gains can be largely attributed to the proposed tokenizer rather than the predictor.
It is also noteworthy that even though iVideoGPT \cite{wu2024ivideogpt} has undergone large-scale pre-training with millions of human and robot manipulation trajectories, our method still achieves a higher aggregate score.
Nevertheless, we observe lower performance on tasks involving narrow contact points, such as \texttt{open drawer} and \texttt{open slide}. 
This seems to arise from the loss of visual details introduced by evaluating in a low-resolution setting to ensure a fair comparison with previous works, consistent with the analysis of \cite{wu2024ivideogpt}.

\subsection{Quantitative Results on Bridge}
While CATER-GEN and VP$^2$ provide controlled synthetic environments that reduce confounding factors and facilitate easier diagnosis of failures such as object disappearance, attribute switching, and identity drift, their low-resolution synthetic setting limits their ability to reflect the real-world visual complexities. 
To complement this setting, we further evaluate on Bridge \cite{ebert2021bridge} to assess robustness under realistic variations in backgrounds, lighting conditions, and object appearances.
As shown in Table~\ref{tab:bridge}, our method also remains effective in real-world environments.

\subsection{Qualitative Examples}
Figure~\ref{fig:cater_qualitative} shows a representative example of experiments on CATER-GEN-v2 comparing the frames generated by MAGE \cite{hu2022make} and our method.
As shown in the top row, the frames generated by MAGE show visual inconsistencies, with objects abruptly changing their attributes or shapes as a result of incorrect semantic transitions.
In contrast, our method makes consistent predictions across consecutive frames, as it makes consistent token assignments over time.
A more comprehensive set of qualitative results across diverse scenarios is provided in the supplementary material.

\subsection{Ablation Studies}
Ablation experiment results on CATER-GEN-v2 are summarized in Table~\ref{tab:cater_ablation}, and we discuss each point below.

\noindent\textbf{Contribution of each term in the loss function.}
Using the contrastive loss ($\mathcal{L}_{\text{NCE}}$) alone improves token stability, but simultaneously reduces codebook utilization to $35.9\%$, implying that the gain is partly driven by representation collapse.
In contrast, introducing diversity regularization ($\mathcal{L}_{\text{reg}}$) alleviates this degeneracy, showing stable token assignment and yielding further gain in prediction quality.
This result confirms that the two terms play complementary roles.

\noindent\textbf{Continuous vs. Discrete latent space.}
To validate the benefit of a discrete latent space, we compare our method with a continuous variant with the same encoder and decoder that models the latent space using a GMM prior, following \cite{jiang2016variational}.
Despite strong reconstruction under a relaxed bottleneck, the continuous latent space is susceptible to error accumulation during autoregressive inference, leading to a sharp drop in generation performance.
In contrast, discretization provides a bounded and stable representation, yielding substantially better generation results.

\noindent\textbf{Number of components (codebook size).}
We observe that increasing the codebook size consistently improves the reconstruction quality.
On the other hand, it can be observed that generation performance varies slightly with the number of components, and we find that $K=128$ works best.
\section{Related Work}
\label{sec:related_work}

\subsection{Video Prediction for Robot Control}
Video prediction can support robot control by forecasting how a scene may evolve under actions or task instructions \cite{du2023learning, ko2023learning, bu2024closed}. Prior work spans text-image-to-video generation conditioned on an initial scene and language instruction \cite{hu2022make}, as well as action-conditioned prediction for model-predictive control \cite{tian2023control}. 

To avoid modeling directly in high-dimensional pixel space, existing methods commonly separate frame tokenization from temporal prediction. Most research has focused on predictor architectures, including autoregressive Transformers \cite{hu2022make, villar2025object}, neural ODEs \cite{chen2018neural, xu2024tiv}, and diffusion models \cite{ho2020denoising, gu2023seer, wang2025tiv}, while largely treating tokenizers trained for individual frame reconstruction as a fixed component.

However, accurate frame reconstruction does not necessarily provide a representation suitable for temporal modeling. 
Nearby observations may receive inconsistent token assignments, making smooth scene evolution more difficult to predict. 
The effect of tokenizer latent structure on temporal consistency, particularly when predictions are used for control, remains underexplored. 
\newcommand{\ablationtitle}[1]{%
    \par
    \begingroup
        \setlength{\fboxsep}{0pt}%
        \hrule height \heavyrulewidth
        \nointerlineskip
        \noindent
        \colorbox{gray!20}{%
            \parbox[c][1.1em][c]{\linewidth}{%
                \hspace{3pt}%
                \scriptsize\itshape #1%
            }%
        }%
    \endgroup
    \par
}

\begin{table}[htb!]
    \centering
    \caption{Ablation experiment results on CATER-GEN-v2 dataset \cite{hu2022make}.}
    \vspace{-0.2cm}
    \label{tab:cater_ablation}

    \ablationtitle{Loss components}

    \resizebox{\linewidth}{!}{%
        \begin{tabular}{lcccccc}
            Method
            & $\Gamma_A \uparrow$
            & $\Gamma_S \downarrow$
            & Util.(\%)
            & gPSNR$\uparrow$
            & gSSIM$\uparrow$
            & gLPIPS$\downarrow$ \\
            \midrule
    
            VQ-VAE
            & 0.4105
            & 0.0808
            & 100.0
            & 33.95
            & 0.9622
            & 0.0472 \\
    
            $\quad+\mathcal{L}_{\mathrm{NCE}}$
            & 0.8240
            & 0.0072
            & 35.9
            & 34.12
            & 0.9621
            & 0.0464 \\
    
            $\quad+\mathcal{L}_{\mathrm{NCE}}+\mathcal{L}_{\mathrm{reg}}$
            & 0.6955
            & 0.0221
            & 94.5
            & \textbf{34.41}
            & \textbf{0.9638}
            & \textbf{0.0454} \\
    
            \bottomrule
        \end{tabular}%
    }

    \vspace{4pt}

    \ablationtitle{Continuous vs.\ discrete latent space}

    \resizebox{\linewidth}{!}{%
        \begin{tabular}{lcccccc}
            Latent space
            & rPSNR$\uparrow$
            & rSSIM$\uparrow$
            & rLPIPS$\downarrow$
            & gPSNR$\uparrow$
            & gSSIM$\uparrow$
            & gLPIPS$\downarrow$ \\
            \midrule

            Continuous
            & \textbf{44.79}
            & \textbf{0.9910}
            & \textbf{0.0150}
            & 31.39
            & 0.9460
            & 0.0777 \\

            Discrete
            & 43.28
            & 0.9895
            & 0.0177
            & \textbf{34.41}
            & \textbf{0.9638}
            & \textbf{0.0454} \\

            \bottomrule
        \end{tabular}%
    }

    \vspace{4pt}

    \ablationtitle{Codebook size}

    \setlength{\tabcolsep}{3pt}
    \resizebox{\linewidth}{!}{%
        \begin{tabular}{lccccccc}
            Size
            & Util.(\%)
            & rPSNR$\uparrow$
            & rSSIM$\uparrow$
            & rLPIPS$\downarrow$
            & gPSNR$\uparrow$
            & gSSIM$\uparrow$
            & gLPIPS$\downarrow$ \\
            \midrule

            $K=64$
            & 100.0
            & 42.70
            & 0.9886
            & 0.0178
            & 34.00
            & 0.9619
            & 0.0466 \\

            $K=128$
            & 94.5
            & \textbf{43.28}
            & 0.9895
            & 0.0177
            & \textbf{34.41}
            & \textbf{0.9638}
            & 0.0454 \\

            $K=256$
            & 92.9
            & \textbf{43.28}
            & \textbf{0.9896}
            & \textbf{0.0164}
            & 34.36
            & 0.9636
            & \textbf{0.0453} \\

            \bottomrule
        \end{tabular}%
    }
\vspace{-0.4cm}
\end{table}

\subsection{Reconstruction-Generation Trade-off}
The autoencoder-based tokenizers are widely used for generative modeling of high-dimensional data.
Their training is typically based on the reconstruction-based objective, so the reconstruction error has been widely believed to be a primary criterion for selecting tokenizers for generative modeling.
However, recent studies \cite{peng2022beit, wang2024image, gu2024rethinking, ramanujan2024worse, zhu2024stabilize, xiong2025gigatok, yao2025reconstruction, li2024imagefolder, chen2025masked, skorokhodov2025improving, zheng2025diffusion} have revealed that the tokenizer with lower reconstruction error does not necessarily lead to better generation performance.

This reconstruction-generation trade-off is closely related to the semantic level of the latent distribution captured by the tokenizer.
Therefore, to mitigate the trade-off, a common strategy is to leverage the semantic latent space of the vision foundation models.
For instance, \cite{li2024imagefolder, xiong2025gigatok, yao2025reconstruction, peng2022beit} leveraged knowledge distillation from a pre-trained vision encoder, whereas \cite{chen2025masked, zheng2025diffusion, zhu2024stabilize} used it as a frozen encoder in the tokenizer.
In this paper, we argue that this trade-off is associated with the unstable tokenization in the tokenizer's latent space due to the insufficient separation of distinct semantics.
Concurrent with our work, recent studies in language modeling similarly identify insufficient representation dispersion as a key factor underlying the performance gap between smaller and larger models \cite{li2025predictive, liu2026dispersion}.

\section{Conclusion}
In this work, we investigate the temporal instability of visual tokenization, a critical bottleneck of video prediction for robot control.
To this end, we analyze the geometry of latent spaces induced by different tokenizers and show that insufficient separation between latent modes results in ambiguous token assignments and unstable temporal predictions.
Building on these insights, we propose a novel tokenizer training approach that promotes clear mode separation and temporally consistent tokenization.
Combined with an autoregressive video prediction model, our framework \texttt{Disco-Vid} achieves state-of-the-art performance on three video prediction benchmarks with different settings.
We hope that our findings will serve as a step toward more reliable and controllable video prediction systems and inspire future research on robot control and world models.
\section{Acknowledgements}
This work was partly supported by the Institute of Information \& Communications Technology Planning \& Evaluation(IITP) grant funded by the Korea government(MSIT) (RS-2022-II220264/40\%; RS-2022-II220951/20\%; RS-2020-II201373/30\%, Artificial Intelligence Graduate School Program(Hanyang University)).
This work was also supported by the Institute of Information \& Communications Technology Planning \& Evaluation(IITP)-ITRC(Information Technology Research Center) grant funded by the Korea government(MSIT) (IITP-2026-RS-2026-25519864, 10\%).
We thank Sang-Heon Lee for helpful discussions and feedback.

\bibliography{aaai2027}

@inproceedings{hu2022make,
  title={Make it move: controllable image-to-video generation with text descriptions},
  author={Hu, Yaosi and Luo, Chong and Chen, Zhenzhong},
  booktitle={Proceedings of the IEEE/CVF Conference on Computer Vision and Pattern Recognition},
  pages={18219--18228},
  year={2022}
}

@article{du2023learning,
  title={Learning universal policies via text-guided video generation},
  author={Du, Yilun and Yang, Sherry and Dai, Bo and Dai, Hanjun and Nachum, Ofir and Tenenbaum, Josh and Schuurmans, Dale and Abbeel, Pieter},
  journal={Advances in neural information processing systems},
  volume={36},
  pages={9156--9172},
  year={2023}
}

@article{ko2023learning,
  title={Learning to act from actionless videos through dense correspondences},
  author={Ko, Po-Chen and Mao, Jiayuan and Du, Yilun and Sun, Shao-Hua and Tenenbaum, Joshua B},
  journal={arXiv preprint arXiv:2310.08576},
  year={2023}
}

@article{bu2024closed,
  title={Closed-loop visuomotor control with generative expectation for robotic manipulation},
  author={Bu, Qingwen and Zeng, Jia and Chen, Li and Yang, Yanchao and Zhou, Guyue and Yan, Junchi and Luo, Ping and Cui, Heming and Ma, Yi and Li, Hongyang},
  journal={Advances in Neural Information Processing Systems},
  volume={37},
  pages={139002--139029},
  year={2024}
}

@article{van2017neural,
  title={Neural discrete representation learning},
  author={Van Den Oord, Aaron and Vinyals, Oriol and others},
  journal={Advances in neural information processing systems},
  volume={30},
  year={2017}
}

@inproceedings{xu2024tiv,
  title={TiV-ODE: A Neural ODE-based Approach for Controllable Video Generation From Text-Image Pairs},
  author={Xu, Yucheng and Li, Nanbo and Goel, Arushi and Yao, Zonghai and Guo, Zijian and Kasaei, Hamidreza and Kasaei, Mohammadreza and Li, Zhibin},
  booktitle={2024 IEEE International Conference on Robotics and Automation (ICRA)},
  pages={14645--14652},
  year={2024},
  organization={IEEE}
}

@inproceedings{wang2025tiv,
  title={Tiv-diffusion: Towards object-centric movement for text-driven image to video generation},
  author={Wang, Xingrui and Li, Xin and Hu, Yaosi and Zhu, Hanxin and Hou, Chen and Lan, Cuiling and Chen, Zhibo},
  booktitle={Proceedings of the AAAI Conference on Artificial Intelligence},
  volume={39},
  number={8},
  pages={7988--7996},
  year={2025}
}

@article{gu2023seer,
  title={Seer: Language instructed video prediction with latent diffusion models},
  author={Gu, Xianfan and Wen, Chuan and Ye, Weirui and Song, Jiaming and Gao, Yang},
  journal={arXiv preprint arXiv:2303.14897},
  year={2023}
}

@article{villar2025object,
  title={Object-Centric Image to Video Generation with Language Guidance},
  author={Villar-Corrales, Angel and Plepi, Gjergj and Behnke, Sven},
  journal={arXiv preprint arXiv:2502.11655},
  year={2025}
}

@article{chen2018neural,
  title={Neural ordinary differential equations},
  author={Chen, Ricky TQ and Rubanova, Yulia and Bettencourt, Jesse and Duvenaud, David K},
  journal={Advances in neural information processing systems},
  volume={31},
  year={2018}
}

@article{ho2020denoising,
  title={Denoising diffusion probabilistic models},
  author={Ho, Jonathan and Jain, Ajay and Abbeel, Pieter},
  journal={Advances in neural information processing systems},
  volume={33},
  pages={6840--6851},
  year={2020}
}

@inproceedings{gu2024rethinking,
  title={Rethinking the objectives of vector-quantized tokenizers for image synthesis},
  author={Gu, Yuchao and Wang, Xintao and Ge, Yixiao and Shan, Ying and Shou, Mike Zheng},
  booktitle={Proceedings of the IEEE/CVF Conference on Computer Vision and Pattern Recognition},
  pages={7631--7640},
  year={2024}
}

@article{zhu2024stabilize,
  title={Stabilize the latent space for image autoregressive modeling: A unified perspective},
  author={Zhu, Yongxin and Li, Bocheng and Zhang, Hang and Li, Xin and Xu, Linli and Bing, Lidong},
  journal={Advances in Neural Information Processing Systems},
  volume={37},
  pages={28636--28661},
  year={2024}
}

@article{wang2024image,
  title={Image understanding makes for a good tokenizer for image generation},
  author={Wang, Luting and Zhao, Yang and Zhang, Zijian and Feng, Jiashi and Liu, Si and Kang, Bingyi},
  journal={Advances in Neural Information Processing Systems},
  volume={37},
  pages={31015--31035},
  year={2024}
}

@article{peng2022beit,
  title={Beit v2: Masked image modeling with vector-quantized visual tokenizers},
  author={Peng, Zhiliang and Dong, Li and Bao, Hangbo and Ye, Qixiang and Wei, Furu},
  journal={arXiv preprint arXiv:2208.06366},
  year={2022}
}

@article{zheng2025diffusion,
  title={Diffusion Transformers with Representation Autoencoders},
  author={Zheng, Boyang and Ma, Nanye and Tong, Shengbang and Xie, Saining},
  journal={arXiv preprint arXiv:2510.11690},
  year={2025}
}

@inproceedings{yao2025reconstruction,
  title={Reconstruction vs. generation: Taming optimization dilemma in latent diffusion models},
  author={Yao, Jingfeng and Yang, Bin and Wang, Xinggang},
  booktitle={Proceedings of the Computer Vision and Pattern Recognition Conference},
  pages={15703--15712},
  year={2025}
}

@article{xiong2025gigatok,
  title={Gigatok: Scaling visual tokenizers to 3 billion parameters for autoregressive image generation},
  author={Xiong, Tianwei and Liew, Jun Hao and Huang, Zilong and Feng, Jiashi and Liu, Xihui},
  journal={arXiv preprint arXiv:2504.08736},
  year={2025}
}

@article{ramanujan2024worse,
  title={When Worse is Better: Navigating the compression-generation tradeoff in visual tokenization},
  author={Ramanujan, Vivek and Tirumala, Kushal and Aghajanyan, Armen and Zettlemoyer, Luke and Farhadi, Ali},
  journal={arXiv preprint arXiv:2412.16326},
  year={2024}
}

@inproceedings{chen2025masked,
  title={Masked autoencoders are effective tokenizers for diffusion models},
  author={Chen, Hao and Han, Yujin and Chen, Fangyi and Li, Xiang and Wang, Yidong and Wang, Jindong and Wang, Ze and Liu, Zicheng and Zou, Difan and Raj, Bhiksha},
  booktitle={Forty-second International Conference on Machine Learning},
  year={2025}
}

@article{li2024imagefolder,
  title={Imagefolder: Autoregressive image generation with folded tokens},
  author={Li, Xiang and Qiu, Kai and Chen, Hao and Kuen, Jason and Gu, Jiuxiang and Raj, Bhiksha and Lin, Zhe},
  journal={arXiv preprint arXiv:2410.01756},
  year={2024}
}

@article{skorokhodov2025improving,
  title={Improving the diffusability of autoencoders},
  author={Skorokhodov, Ivan and Girish, Sharath and Hu, Benran and Menapace, Willi and Li, Yanyu and Abdal, Rameen and Tulyakov, Sergey and Siarohin, Aliaksandr},
  journal={arXiv preprint arXiv:2502.14831},
  year={2025}
}

@article{oquab2023dinov2,
  title={Dinov2: Learning robust visual features without supervision},
  author={Oquab, Maxime and Darcet, Timoth{\'e}e and Moutakanni, Th{\'e}o and Vo, Huy and Szafraniec, Marc and Khalidov, Vasil and Fernandez, Pierre and Haziza, Daniel and Massa, Francisco and El-Nouby, Alaaeldin and others},
  journal={arXiv preprint arXiv:2304.07193},
  year={2023}
}

@inproceedings{zhang2018unreasonable,
  title={The unreasonable effectiveness of deep features as a perceptual metric},
  author={Zhang, Richard and Isola, Phillip and Efros, Alexei A and Shechtman, Eli and Wang, Oliver},
  booktitle={Proceedings of the IEEE conference on computer vision and pattern recognition},
  pages={586--595},
  year={2018}
}

@article{ren2025beyond,
  title={Beyond next-token: Next-x prediction for autoregressive visual generation},
  author={Ren, Sucheng and Yu, Qihang and He, Ju and Shen, Xiaohui and Yuille, Alan and Chen, Liang-Chieh},
  journal={arXiv preprint arXiv:2502.20388},
  year={2025}
}

@article{girdhar2019cater,
  title={Cater: A diagnostic dataset for compositional actions and temporal reasoning},
  author={Girdhar, Rohit and Ramanan, Deva},
  journal={arXiv preprint arXiv:1910.04744},
  year={2019}
}

@misc{kannan2021robodesk,
  title={Robodesk: A multi-task reinforcement learning benchmark},
  author={Kannan, Harini and Hafner, Danijar and Finn, Chelsea and Erhan, Dumitru},
  year={2021}
}

@article{huynh2008scope,
  title={Scope of validity of PSNR in image/video quality assessment},
  author={Huynh-Thu, Quan and Ghanbari, Mohammed},
  journal={Electronics letters},
  volume={44},
  number={13},
  pages={800--801},
  year={2008},
  publisher={IET}
}

@article{wang2004image,
  title={Image quality assessment: from error visibility to structural similarity},
  author={Wang, Zhou and Bovik, Alan C and Sheikh, Hamid R and Simoncelli, Eero P},
  journal={IEEE transactions on image processing},
  volume={13},
  number={4},
  pages={600--612},
  year={2004},
  publisher={IEEE}
}

@article{kim2024stream,
  title={Stream: Spatio-temporal evaluation and analysis metric for video generative models},
  author={Kim, Pum Jun and Kim, Seojun and Yoo, Jaejun},
  journal={arXiv preprint arXiv:2403.09669},
  year={2024}
}

@article{dosovitskiy2020image,
  title={An image is worth 16x16 words: Transformers for image recognition at scale},
  author={Dosovitskiy, Alexey},
  journal={arXiv preprint arXiv:2010.11929},
  year={2020}
}

@article{yu2021vector,
  title={Vector-quantized image modeling with improved vqgan},
  author={Yu, Jiahui and Li, Xin and Koh, Jing Yu and Zhang, Han and Pang, Ruoming and Qin, James and Ku, Alexander and Xu, Yuanzhong and Baldridge, Jason and Wu, Yonghui},
  journal={arXiv preprint arXiv:2110.04627},
  year={2021}
}

@article{hu2023benchmark,
  title={A benchmark for controllable text-image-to-video generation},
  author={Hu, Yaosi and Luo, Chong and Chen, Zhenzhong},
  journal={IEEE Transactions on Multimedia},
  volume={26},
  pages={1706--1719},
  year={2023},
  publisher={IEEE}
}

@article{babaeizadeh2021fitvid,
  title={Fitvid: Overfitting in pixel-level video prediction},
  author={Babaeizadeh, Mohammad and Saffar, Mohammad Taghi and Nair, Suraj and Levine, Sergey and Finn, Chelsea and Erhan, Dumitru},
  journal={arXiv preprint arXiv:2106.13195},
  year={2021}
}

@article{villegas2019high,
  title={High fidelity video prediction with large stochastic recurrent neural networks},
  author={Villegas, Ruben and Pathak, Arkanath and Kannan, Harini and Erhan, Dumitru and Le, Quoc V and Lee, Honglak},
  journal={Advances in Neural Information Processing Systems},
  volume={32},
  year={2019}
}

@article{voleti2022mcvd,
  title={Mcvd-masked conditional video diffusion for prediction, generation, and interpolation},
  author={Voleti, Vikram and Jolicoeur-Martineau, Alexia and Pal, Chris},
  journal={Advances in neural information processing systems},
  volume={35},
  pages={23371--23385},
  year={2022}
}

@article{minderer2019unsupervised,
  title={Unsupervised learning of object structure and dynamics from videos},
  author={Minderer, Matthias and Sun, Chen and Villegas, Ruben and Cole, Forrester and Murphy, Kevin P and Lee, Honglak},
  journal={Advances in Neural Information Processing Systems},
  volume={32},
  year={2019}
}

@article{gupta2022maskvit,
  title={Maskvit: Masked visual pre-training for video prediction},
  author={Gupta, Agrim and Tian, Stephen and Zhang, Yunzhi and Wu, Jiajun and Mart{\'\i}n-Mart{\'\i}n, Roberto and Fei-Fei, Li},
  journal={arXiv preprint arXiv:2206.11894},
  year={2022}
}

@article{wu2024ivideogpt,
  title={ivideogpt: Interactive videogpts are scalable world models},
  author={Wu, Jialong and Yin, Shaofeng and Feng, Ningya and He, Xu and Li, Dong and Hao, Jianye and Long, Mingsheng},
  journal={Advances in Neural Information Processing Systems},
  volume={37},
  pages={68082--68119},
  year={2024}
}

@inproceedings{williams2016aggressive,
  title={Aggressive driving with model predictive path integral control},
  author={Williams, Grady and Drews, Paul and Goldfain, Brian and Rehg, James M and Theodorou, Evangelos A},
  booktitle={2016 IEEE international conference on robotics and automation (ICRA)},
  pages={1433--1440},
  year={2016},
  organization={IEEE}
}

@article{tian2023control,
  title={A control-centric benchmark for video prediction},
  author={Tian, Stephen and Finn, Chelsea and Wu, Jiajun},
  journal={arXiv preprint arXiv:2304.13723},
  year={2023}
}

@article{song2025selective,
  title={Selective Underfitting in Diffusion Models},
  author={Song, Kiwhan and Kim, Jaeyeon and Chen, Sitan and Du, Yilun and Kakade, Sham and Sitzmann, Vincent},
  journal={arXiv preprint arXiv:2510.01378},
  year={2025}
}

@article{bhattacharyya1943measure,
  title={On a measure of divergence between two statistical populations defined by their probability distribution},
  author={Bhattacharyya, Anil},
  journal={Bulletin of the Calcutta Mathematical Society},
  volume={35},
  pages={99--110},
  year={1943}
}

@article{oord2018representation,
  title={Representation learning with contrastive predictive coding},
  author={Oord, Aaron van den and Li, Yazhe and Vinyals, Oriol},
  journal={arXiv preprint arXiv:1807.03748},
  year={2018}
}

@article{jiang2016variational,
  title={Variational deep embedding: An unsupervised and generative approach to clustering},
  author={Jiang, Zhuxi and Zheng, Yin and Tan, Huachun and Tang, Bangsheng and Zhou, Hanning},
  journal={arXiv preprint arXiv:1611.05148},
  year={2016}
}

@article{li2025predictive,
  title={On the Predictive Power of Representation Dispersion in Language Models},
  author={Li, Yanhong and Li, Ming and Livescu, Karen and Zhou, Jiawei},
  journal={arXiv preprint arXiv:2506.24106},
  year={2025}
}

@article{liu2026dispersion,
  title={Dispersion Loss Counteracts Embedding Condensation and Improves Generalization in Small Language Models},
  author={Liu, Chen and Sun, Xingzhi and Xiao, Xi and Van Tassel, Alexandre and Xu, Ke and Reimann, Kristof and Liao, Danqi and Gerstein, Mark and Wang, Tianyang and Wang, Xiao and others},
  journal={arXiv preprint arXiv:2602.00217},
  year={2026}
}

@article{ebert2021bridge,
  title={Bridge data: Boosting generalization of robotic skills with cross-domain datasets},
  author={Ebert, Frederik and Yang, Yanlai and Schmeckpeper, Karl and Bucher, Bernadette and Georgakis, Georgios and Daniilidis, Kostas and Finn, Chelsea and Levine, Sergey},
  journal={arXiv preprint arXiv:2109.13396},
  year={2021}
}

@inproceedings{huh2023straightening,
  title={Straightening out the straight-through estimator: Overcoming optimization challenges in vector quantized networks},
  author={Huh, Minyoung and Cheung, Brian and Agrawal, Pulkit and Isola, Phillip},
  booktitle={International Conference on Machine Learning},
  pages={14096--14113},
  year={2023},
  organization={PMLR}
}

@inproceedings{finn2017deep,
  title={Deep visual foresight for planning robot motion},
  author={Finn, Chelsea and Levine, Sergey},
  booktitle={2017 IEEE international conference on robotics and automation (ICRA)},
  pages={2786--2793},
  year={2017},
  organization={IEEE}
}


\clearpage
\setcounter{page}{1}
\renewcommand{\thesection}{\Alph{section}}
\setcounter{section}{0}
\maketitlesupplementary

\section{Theoretical Support}

We show that insufficient separation between competing latent modes directly
increases the probability of inconsistent token assignments, even when two
observations originate from the same underlying mode.

\begin{proposition}[Mode overlap increases assignment inconsistency]
\label{proposition1}
Let \(C\in\{1,2\}\) have equal prior probabilities, and suppose that the two
latent modes follow
\begin{align}
    X\mid C=k \sim \mathcal{N}(\mu_k,\Sigma),
    \qquad k\in\{1,2\},
\end{align}
where \(\mu_1\neq\mu_2\) and \(\Sigma\succ0\). Define the MAP mode assignment and the separation between the two modes as
\begin{align}
    q(x)
    &:=\operatorname*{arg\,max}_{k\in\{1,2\}}
       \Pr(C=k\mid X=x),\\
    \Delta
    &:=\sqrt{
        (\mu_1-\mu_2)^\top
        \Sigma^{-1}
        (\mu_1-\mu_2)
    }.
\end{align}
Let \(X\) and \(X'\) be conditionally independent observations from the same mode. Then, for either $k\in\{1,2\}$,
\begin{align}
    \Pr\!\left(q(X)\neq q(X')\mid C=k\right)
    =2\epsilon_\Delta(1-\epsilon_\Delta),
\end{align}
where $\epsilon_\Delta\triangleq\Phi\!\left(-\frac{\Delta}{2}\right)$, and $\Phi(\cdot)$ denotes the standard normal cumulative distribution.

The disagreement probability is strictly decreasing in $\Delta$. Therefore, poorly separated modes are more likely to assign different tokens to observations from the same underlying mode, whereas stronger mode separation promotes stable token assignments.
\end{proposition}

\begin{proof}
Under equal priors and a shared covariance, the MAP assignment is determined by the log-likelihood ratio
\begin{align}
    g(x)
    &\triangleq
    \log\frac{p(x\mid C=1)}{p(x\mid C=2)}\\
    &=
    (\mu_1-\mu_2)^\top\Sigma^{-1}
    \left(x-\frac{\mu_1+\mu_2}{2}\right).
\end{align}
In particular, \(q(x)=1\) if \(g(x)\geq0\), and \(q(x)=2\) otherwise. Under the two components, the discriminant follows
\begin{align}
    g(X)\mid C=1
    &\sim
    \mathcal{N}\!\left(\frac{\Delta^2}{2},\Delta^2\right),\\
    g(X)\mid C=2
    &\sim
    \mathcal{N}\!\left(-\frac{\Delta^2}{2},\Delta^2\right).
\end{align}
Thus, the MAP error probability is identical for both modes:
\begin{align}
    \Pr(q(X)\neq C\mid C=k)
    =\Phi\!\left(-\frac{\Delta}{2}\right)
    =\epsilon_\Delta.
\end{align}
The assignments of $X$ and $X'$ differ exactly when one observation is correctly assigned, and the other is misassigned. Conditional independence therefore gives
\begin{align}
    \Pr\!\left(q(X)\neq q(X')\mid C=k\right)
    &=2\epsilon_\Delta(1-\epsilon_\Delta).
\end{align}
Finally,
\begin{align}
    \frac{d}{d\Delta}
    \left[2\epsilon_\Delta(1-\epsilon_\Delta)\right]
    &=
    -\phi\!\left(\frac{\Delta}{2}\right)
     (1-2\epsilon_\Delta)
    <0,
\end{align}
where $\phi$ is the standard normal density. Hence, the assignment disagreement probability decreases as the modes become more separated.
\end{proof}

\paragraph{Implication for the proposed NCE objective.}
For the assigned code \(q=q(x)\), define the distance margin to the closest
competing code as
\begin{align}
    m(x)
    \triangleq
    \min_{k\neq q}
    \left[d(x,z_k)-d(x,z_q)\right].
\end{align}
The per-sample NCE loss from Eq.~\ref{eq:nce} can be written as
\begin{align}
    \ell_{\mathrm{NCE}}(x)
    &=
    \log\left(
        1+
        \sum_{k\neq q}
        \exp\left[
            -\frac{d(x,z_k)-d(x,z_q)}{\tau}
        \right]
    \right)\\
    &\geq
    \log\left(1+\exp\left[-\frac{m(x)}{\tau}\right]\right).
\end{align}
Consequently,
\begin{align}
    m(x)
    \geq
    -\tau\log\left(
        e^{\ell_{\mathrm{NCE}}(x)}-1
    \right).
\end{align}
Therefore, reducing the NCE loss raises a lower bound on the distance margin between the assigned code and its closest competitor, consistent with the relationship between mode separation and assignment ambiguity characterized in Proposition~\ref{proposition1}.

\section{Latent Space Analysis}
In this section, we describe a detailed experimental setup of the latent space analysis in the main paper.
For a fair comparison, all three tokenizer training approaches use the same VQ-VAE baseline \cite{van2017neural} with ViTs \cite{dosovitskiy2020image} as both encoder and decoder.
We follow the official implementation for VA-VAE \cite{yao2025reconstruction} and RAE \cite{zheng2025diffusion}, but a vector quantization bottleneck is included to compute the temporal token-assignment stability (Eq. \ref{eq:agreement}, \ref{eq:dist_shift}).
The temporal token-assignment stability is computed by averaging the values over all transitions between adjacent frames in the test split of the CATER-GEN-v2 dataset.

To jointly consider continuous latent geometry, independent of the effects of vector quantization, we estimate posterior entropy $\hat{H}[r(\mathbf{x})]$ (Eq. \ref{eq:posterior_entropy}) in Table \ref{tab:latent_analysis} by fitting a Gaussian mixture model (GMM) on encoder feature maps produced by different tokenizers.
To this end, we randomly sample $50$ frames from the CATER-GEN-v2 dataset.
For each frame, we pass it through the encoder of each tokenizer in Table \ref{tab:latent_analysis} and gather the resulting $16\times 16$ encoder feature maps before the vector quantization.
These feature maps are flattened and concatenated to form a set of latent representations $\{\mathbf{x}_i\in\mathbb{R}^d\}_{i=1}^N$ for GMM fitting, where $N=12{,}800$ samples are used.

We approximate the empirical latent distribution with a GMM having $K$ Gaussian components whose covariances are constrained to be diagonal, and estimate its parameters using the expectation-maximization (EM) algorithm.
For each set of latent representations produced by different tokenizers, the number of components $K$ is determined by the Bayesian information criterion (BIC) over a set of candidate values.
It is worth noting that, to accurately characterize each latent distribution, enforcing the same number of mixture components across tokenizers is neither necessary nor optimal.
This strategy is consistent with common practice in prior latent space analysis \cite{chen2025masked}.
After fitting a GMM to obtain a parametric model of the distribution over each set of latent tokens, the posterior entropy $\hat{H}[r(\mathbf{x})]$ is computed according to Eq. \ref{eq:posterior_entropy}.

There is already a line of work that analyzes latent space with generative models.
For example, \cite{chen2025masked} focuses on the number of modes in the latent distribution, and \cite{song2025selective} employs a Bhattacharyya coefficient \cite{bhattacharyya1943measure}.
However, what distinguishes our method from these prior works is that it (i) takes the variance structure of each mode into account rather than merely counting the number of modes, and (ii) yields a more reliable measure of overlap in the presence of multiple modes than approaches based on the Bhattacharyya coefficient.

\section{Benchmarks}
\noindent\textbf{CATER-GEN} is a benchmark for the evaluation of text-image-to-video (TI2V) generation, where the goal is to predict future frames from a single context image and a natural language description of the target state \cite{hu2022make}.
Due to the highly limited range of object counts and attributes in v1 (i.e., only two objects with the same colors), we use v2 for a more robust evaluation of object-level semantic consistency in the synthesized frames.
The CATER-GEN-v2 consists of 30k synthetic videos, 24k for the train split and 6k for the test, each rendered similar to \cite{girdhar2019cater}.
Both our tokenizer and autoregressive predictor were trained on 24k training videos, and we report evaluation results on the 6k test data.

\noindent\textbf{VP$^2$} aims at control-centric evaluation of visual planning methods that are based on the video prediction \cite{tian2023control}.
To be precise, it standardizes all the components of the downstream policy and evaluates video prediction models in terms of task success rate.
We use the RoboDesk \cite{kannan2021robodesk} environment to evaluate the generalization across diverse tabletop manipulation skills.
There are seven task categories, each associated with 5k trajectories for video prediction model training.
Each trajectory has a fixed length of 35 time steps, each of which has a paired sequence of RGB frames and the action taken at each step by the scripted policy.
\newcommand{\configtitle}[1]{%
    \rowcolor{gray!15}
    \multicolumn{4}{l}{\textbf{#1}} \\
}
\begin{table}[htb!]
    \centering
    \small
    \caption{Configurations of the proposed method for experiments on CATER-GEN-v2 \cite{hu2022make}, VP$^2$ \cite{tian2023control}, and Bridge \cite{ebert2021bridge}.}
    \label{tab:configurations}
    \vspace{-0.2cm}

    \resizebox{\linewidth}{!}{%
        \begin{tabular}{lccc}
            \toprule
            Configuration & CATER-GEN-v2 & VP$^2$ & Bridge \\
            \midrule

            \configtitle{Prediction setup}

            Frame resolution
            & $128 \times 128$
            & $64 \times 64$
            & $256\times 256$ \\

            Context
            & $I_0$, language
            & $I_{0:1}$, action
            & $I_0$, language \\

            Target frames
            & $I_{1:9}$
            & $I_{2:11}$
            & $I_{1:9}$ \\

            \midrule
            \configtitle{Tokenizer}

            Encoder
            & ViT-B
            & ViT-B
            & ViT-B \\

            Decoder
            & ViT-B
            & ViT-B
            & ViT-B \\
            
            \#Codes
            & 128
            & 128
            & 256 \\

            Latent resolution
            & $16 \times 16$
            & $8 \times 8$
            & $16 \times 16$ \\
            
            Epochs
            & 70 
            & 150 
            & 100 \\

            Batch size
            & 64
            & 64 
            & 24 \\

            Learning rate
            & 1e-4
            & 1e-4
            & 1e-4 \\

            LR schedule
            & const.
            & const.
            & const. \\

            $\gamma_1, \gamma_2$
            & 0.01, 0.1 
            & 0.01, 0.1 
            & 0.01, 0.1 \\

            \midrule
            \configtitle{Predictor}

            Backbone
            & Transformer
            & Transformer
            & Transformer \\

            Cond. encoder
            & Transformer
            & Transformer
            & Bert (frozen) \\

            Hidden dim.
            & 512
            & 512
            & 512 \\

            \#Heads
            & 16
            & 16
            & 16 \\

            \#Layers
            & 6
            & 12
            & 6 \\

            Conditioning
            & cross-attention
            & AdaLN
            & cross-attention \\

            Epochs
            & 200
            & 500
            & 200 \\

            Batch size
            & 16
            & 16
            & 16 \\

            Learning rate
            & 1e-4
            & 2.5e-4
            & 1e-4 \\

            LR schedule
            & cosine
            & cosine
            & cosine \\

            \bottomrule
        \end{tabular}%
    }
    \vspace{-0.4cm}
\end{table}
The action space $\mathcal{A}\in\mathbb{R}^5$ consists of end-effector position, wrist angle, and a gripper command.

\noindent\textbf{Bridge} dataset consists of real-world robotic manipulation videos captured from physical environments \cite{ebert2021bridge}.
Similar to CATER-GEN-v2, task specifications are provided as language instructions, but those in Bridge are more linguistically diverse because they are authored by human annotators.
Following \cite{wang2025tiv}, we use videos from tabletop manipulation scenarios with three different backgrounds (\texttt{dark\_wood}, \texttt{light\_wood}, and \texttt{white}).

\section{Implementation Details}
To facilitate reproducibility, we summarize the configurations for each experiment in Table \ref{tab:configurations}.
Below, we further describe the model-predictive control (MPC) procedure used for downstream control evaluation and report the computational resources required for training and evaluation.

\noindent\textbf{MPC.}
We use the model-predictive path integral (MPPI) \cite{williams2016aggressive} for downstream control evaluation, which is a default planner in \cite{tian2023control}. 
Specifically, it samples candidate action sequences at each control step and evaluates them by rolling out the learned video prediction model.
The sampling distribution is updated according to the resulting task scores, which measure the discrepancy between the predicted observations and the goal.
The first action of the optimized sequence is executed, and planning is repeated from the newly observed state.

\noindent\textbf{Computing resources.}
All experiments were conducted on a compute node equipped with four NVIDIA A100 PCIe GPUs with 40GB of memory each, two Intel Xeon Gold 6326 CPUs, and 512GiB of system memory. 
The software environment consisted of Python 3.10.13, PyTorch 2.1.0, CUDA 12.1, and cuDNN 8.9.2.
We use Hugging Face \texttt{Accelerate} for multi-GPU training.

\section{Additional Qualitative Examples}
\begin{figure*}[p]
    \centering
    \includegraphics[width=\linewidth]{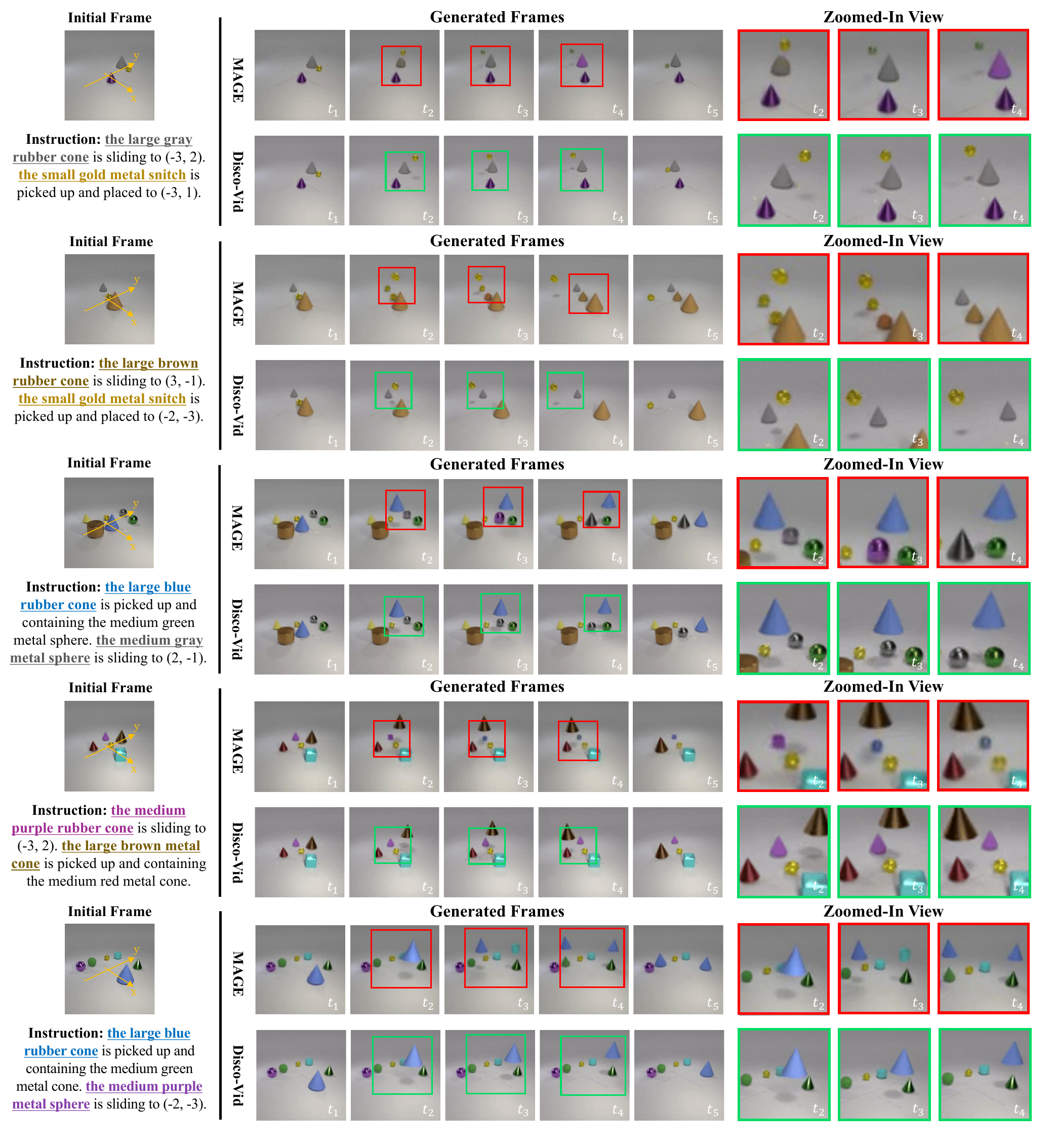}
    \caption{Additional qualitative examples from the CATER-GEN-v2 dataset by comparing the generated frames between MAGE \cite{hu2022make} and the proposed method (\texttt{Disco-Vid}).}
    \label{fig:cater_qualitative_total}
\end{figure*}

\begin{figure*}
    \centering
    \includegraphics[width=\linewidth,height=0.9\textheight,keepaspectratio]{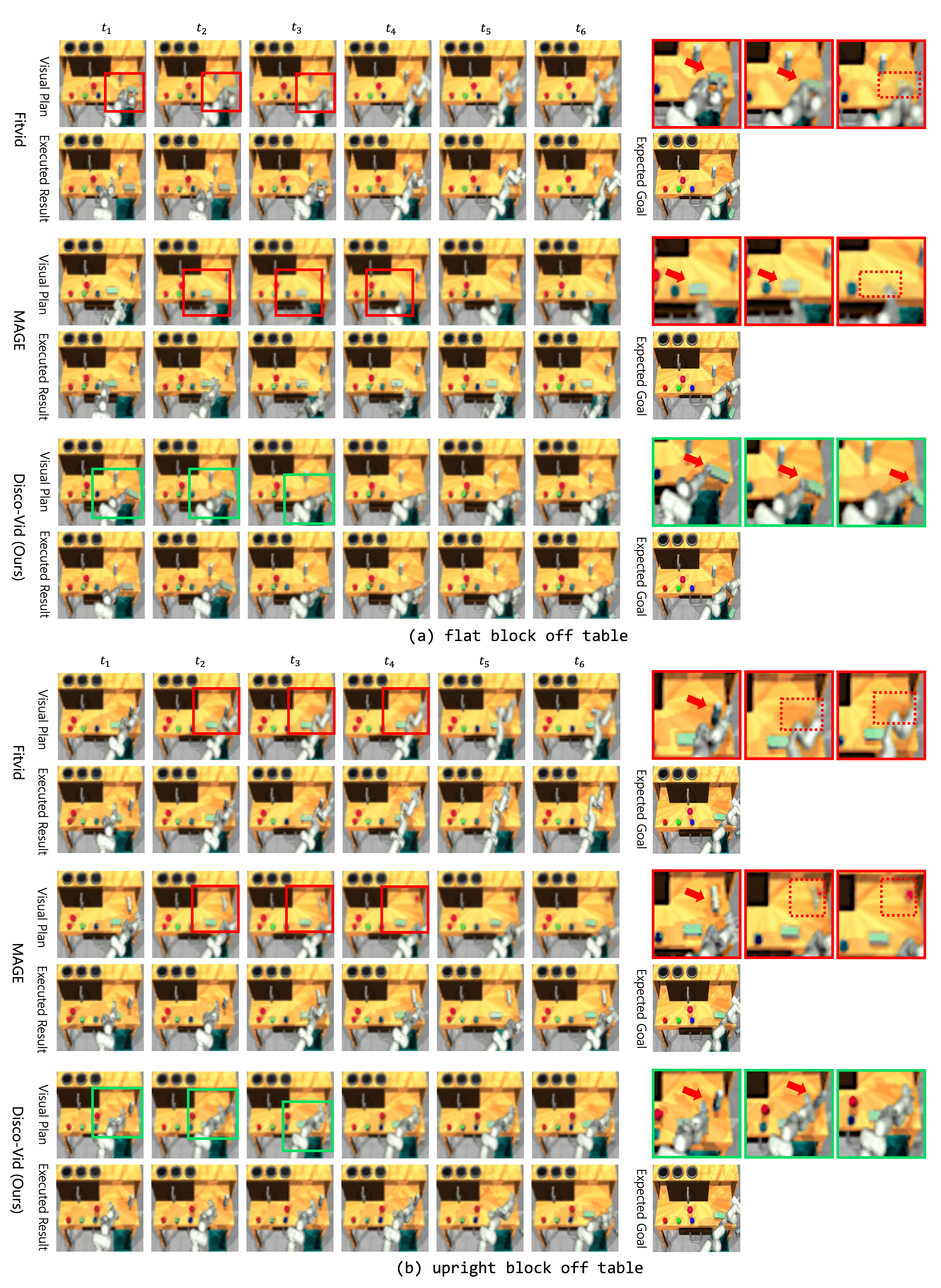}
    \caption{Additional comparison of visual plan rollouts and corresponding execution results between FitVid \cite{babaeizadeh2021fitvid}, MAGE \cite{hu2022make}, and the proposed method (\texttt{Disco-Vid}) for two tasks: (a) \texttt{flat block off table} and (b) \texttt{upright block off table}.}\label{fig:vp2_qualitative_total}
\end{figure*}

We complement the qualitative analysis in the main paper with a broader set of generated rollouts.
Figure~\ref{fig:cater_qualitative_total} presents additional text-image-to-video (TI2V) generation results on CATER-GEN-v2, extending the examples reported in Figure~\ref{fig:cater_qualitative} of the main paper.
Figure~\ref{fig:vp2_qualitative_total} further investigates the downstream control implications by comparing our method against FitVid~\cite{babaeizadeh2021fitvid} and MAGE~\cite{hu2022make} on two representative tasks: \texttt{flat block off table} and \texttt{upright block off table}.
Consistent with Figure~\ref{fig:fig1} of the main paper, these examples illustrate how semantic inconsistencies emerging during visual-plan rollouts can corrupt task-relevant predictions and ultimately result in control failure.

\clearpage

\clearpage

\end{document}